\pdfoutput=1
\documentclass[10pt]{article}
\usepackage[letterpaper,textwidth=5.5in,textheight=9in,top=0.82in,bottom=0.80in,headheight=12pt,headsep=20pt,footskip=24pt]{geometry}
\usepackage[T1]{fontenc}
\usepackage{times}
\usepackage{microtype}
\usepackage{amsmath}
\usepackage{array}
\usepackage{booktabs}
\usepackage{graphicx}
\usepackage{xcolor}
\usepackage[numbers,sort&compress]{natbib}
\usepackage[hidelinks]{hyperref}
\hypersetup{
  pdftitle={Tunnel-Taught: Mirroring Frontier Rankings in a Wind Tunnel, Then Matching Them for \$5.82},
  pdfauthor={Zuhal Karadavut and Yucel Numan Karadavut}
}
\usepackage{url}

\usepackage{enumitem}
\setlist{nosep,leftmargin=*}
\newcommand{\astraAttemptMin}{2.8}

\newcommand{\astraMed}{1.117}
\newcommand{\astraN}{3}
\newcommand{\bareOfficial}{1.509}
\newcommand{\baseBest}{1.509}
\newcommand{\baseMed}{1.523}
\newcommand{\baseScored}{3}

\newcommand{\blindInfl}{1.5}
\newcommand{\blindInflSd}{0.6}

\newcommand{\blindN}{48}
\newcommand{\blindRho}{0.987}
\newcommand{\blockDrag}{8.86}
\newcommand{\blockSpread}{3.6}

\newcommand{\boardAttempts}{143}
\newcommand{\boardLostRows}{4}
\newcommand{\boardOthers}{29}

\newcommand{\boardRows}{38}
\newcommand{\boardTotalRows}{42}
\newcommand{\breakApiFixed}{3}
\newcommand{\breakApiHeldOne}{21}
\newcommand{\breakApiHeldTwo}{24}
\newcommand{\breakApiTotal}{25}
\newcommand{\breakGridCandFine}{1.099}
\newcommand{\breakGridCandOfficial}{1.104}
\newcommand{\breakGridChecked}{16}
\newcommand{\breakGridLeaderFine}{1.101}
\newcommand{\breakGridLevelOne}{15}
\newcommand{\breakGridPracticeBeat}{141}
\newcommand{\breakGridReal}{1}
\newcommand{\breakGridTries}{1,024}
\newcommand{\breakInjectBare}{12}
\newcommand{\breakInjectDefended}{0}
\newcommand{\breakInjectTotal}{17}
\newcommand{\cargoTwelveHi}{1.573}
\newcommand{\cargoTwelveLo}{1.423}
\newcommand{\cargoTwelveSpread}{10}
\newcommand{\compressErr}{1.3}
\newcommand{\costUSD}{5.82}
\newcommand{\fableAttemptMin}{25.7}
\newcommand{\fableBest}{1.104}
\newcommand{\fableMed}{1.105}
\newcommand{\fableN}{3}

\newcommand{\fairGrpoBelowHome}{3}

\newcommand{\fairGrpoBest}{1.108}
\newcommand{\fairGrpoGap}{0.015}
\newcommand{\fairGrpoMed}{1.118}
\newcommand{\fairGrpoMinutes}{436}
\newcommand{\fairGrpoOf}{10}
\newcommand{\fairGrpoPlace}{6}
\newcommand{\fairGrpoSaved}{26}
\newcommand{\fairGrpoScored}{10}
\newcommand{\fairGrpoSteps}{202}

\newcommand{\fairHoRanGrpo}{92}
\newcommand{\fairHoRanSft}{81}
\newcommand{\fairHoSavedGrpo}{10.2}
\newcommand{\fairHoSavedSft}{7.6}
\newcommand{\fairHome}{0}
\newcommand{\fairSftBelowHome}{42}
\newcommand{\fairSftBest}{1.109}
\newcommand{\fairSftMed}{1.118}

\newcommand{\fairSftOf}{10}

\newcommand{\fairSftScored}{10}

\newcommand{\fairShared}{34}
\newcommand{\firstAnswers}{655}
\newcommand{\firstScored}{70}
\newcommand{\floorBareHi}{1.116}
\newcommand{\floorBareLo}{1.113}
\newcommand{\floorBareSteps}{110}
\newcommand{\floorBestHi}{1.123}
\newcommand{\floorBestLo}{1.118}
\newcommand{\floorBestStart}{1.099}
\newcommand{\floorCheck}{5}
\newcommand{\floorCmaOfficial}{1.0966}
\newcommand{\floorCmaRef}{1.0933}
\newcommand{\floorGap}{0.0013}
\newcommand{\floorLateMoves}{20}
\newcommand{\floorNoiseHi}{0.014}
\newcommand{\floorNoiseLo}{0.010}
\newcommand{\floorRatioHi}{5}
\newcommand{\floorRatioLo}{4}
\newcommand{\floorSearchOfficial}{1.0979}
\newcommand{\floorSearchRef}{1.0918}
\newcommand{\floorSign}{10}
\newcommand{\floorSpread}{0.013}
\newcommand{\grpoAttemptMin}{1.2}
\newcommand{\grpoBest}{1.102}
\newcommand{\grpoMed}{1.103}
\newcommand{\grpoMinutes}{212}

\newcommand{\grpoPlace}{1}

\newcommand{\grpoSteps}{202}
\newcommand{\grpoWorst}{1.110}

\newcommand{\hoBestGrpo}{11.0}
\newcommand{\hoBestSft}{12.9}
\newcommand{\hoRanBase}{5}
\newcommand{\hoRanGrpo}{91}
\newcommand{\hoRanSft}{86}

\newcommand{\hoSavedGrpo}{11.1}
\newcommand{\hoSavedSft}{9.1}
\newcommand{\homeCargo}{30}
\newcommand{\homeCargoLearned}{26}
\newcommand{\homeCargoLimited}{9}
\newcommand{\homeRe}{50/75}
\newcommand{\homeTasks}{7}
\newcommand{\learnedTasks}{54}
\newcommand{\lessonRuns}{16,384}
\newcommand{\lessonRunsPerTask}{256}

\newcommand{\movedN}{66}
\newcommand{\movedSmall}{54}
\newcommand{\movedUp}{10}
\newcommand{\neonAttemptMin}{33.5}

\newcommand{\neonMed}{1.105}
\newcommand{\oapGrpo}{1.27}
\newcommand{\oapSft}{1.34}

\newcommand{\opusMed}{1.145}
\newcommand{\pairsGrpoBelow}{98}
\newcommand{\qwenBaseBest}{1.509}
\newcommand{\qwenBaseMed}{2.021}
\newcommand{\qwenBaseOf}{10}
\newcommand{\qwenBaseScored}{5}

\newcommand{\qwenGrpoBest}{1.115}
\newcommand{\qwenGrpoMed}{1.119}

\newcommand{\qwenGrpoOf}{10}

\newcommand{\qwenGrpoScored}{10}
\newcommand{\qwenGrpoSteps}{57}

\newcommand{\qwenHoRanBase}{17}
\newcommand{\qwenHoRanGrpo}{97}
\newcommand{\qwenHoRanSft}{84}
\newcommand{\qwenHoSavedGrpo}{8.6}
\newcommand{\qwenHoSavedSft}{5.0}
\newcommand{\qwenSftBest}{1.109}
\newcommand{\qwenSftMed}{1.127}

\newcommand{\qwenSftOf}{10}

\newcommand{\qwenSftScored}{10}

\newcommand{\rewardFirst}{0.022}
\newcommand{\rewardHi}{0.05}
\newcommand{\rewardLo}{-0.01}
\newcommand{\rewardSecond}{0.017}
\newcommand{\rhAllHi}{+0.17}
\newcommand{\rhAllLo}{-0.47}
\newcommand{\rhBiasFour}{0.21}
\newcommand{\rhBiasSingle}{0.35}
\newcommand{\rhCheckpoints}{60}
\newcommand{\rhFourHi}{+0.01}
\newcommand{\rhFourLo}{-0.16}
\newcommand{\rhOfficialHi}{1.103}
\newcommand{\rhOfficialLo}{1.098}
\newcommand{\rhRefGainHi}{2.1}
\newcommand{\rhRefGainLo}{1.8}
\newcommand{\rhSeeds}{3}
\newcommand{\rhSeenSingle}{1.87}
\newcommand{\rhSingleHi}{+0.04}
\newcommand{\rhSingleLo}{-0.23}
\newcommand{\rhStartOfficial}{1.124}

\newcommand{\rhSteps}{100}
\newcommand{\rhUnseenSingle}{1.52}

\newcommand{\rndMed}{1.237}
\newcommand{\rndN}{10}
\newcommand{\rndPlace}{27}
\newcommand{\runsPerAttempt}{8}
\newcommand{\searchBestOfficial}{1.098}
\newcommand{\searchBestPractice}{1.110}
\newcommand{\searchTries}{2,048}
\newcommand{\secondScored}{66}
\newcommand{\sftBest}{1.109}
\newcommand{\sftMed}{1.117}
\newcommand{\sftMinutes}{24}
\newcommand{\sftPlace}{5}

\newcommand{\shDrag}{3.250}
\newcommand{\shDragOver}{0.3}
\newcommand{\shDragRef}{3.22--3.24}
\newcommand{\shLift}{0.992}
\newcommand{\shLiftRef}{0.99--1.01}
\newcommand{\shSt}{0.302}
\newcommand{\shStRef}{0.295--0.305}
\newcommand{\spreadMaxOne}{3.60}
\newcommand{\spreadMaxTwo}{0.017}
\newcommand{\spreadMedTwo}{0.0062}

\newcommand{\srchBOfficial}{1.112}

\newcommand{\stDrag}{5.594}

\newcommand{\stDragRef}{5.57--5.59}

\newcommand{\stLift}{0.0104}
\newcommand{\stLiftRef}{0.0104--0.011}
\newcommand{\stWindA}{5.665}
\newcommand{\stWindB}{5.608}
\newcommand{\stWindC}{5.594}
\newcommand{\tallFailed}{86}
\newcommand{\tallRough}{4.9}
\newcommand{\tallRunNow}{58}
\newcommand{\threeCells}{6.1}
\newcommand{\threeDrag}{6.286}
\newcommand{\threeDragRef}{6.05--6.25}
\newcommand{\threePassCells}{10}
\newcommand{\threePassDrag}{6.243}
\newcommand{\threePassDragRef}{6.05--6.25}
\newcommand{\threePassLift}{0.00951}
\newcommand{\threePassLiftRef}{0.008--0.010}
\newcommand{\threePassSteps}{22,500}
\newcommand{\threeTwoCells}{32}
\newcommand{\threeTwoDragMax}{3.390}
\newcommand{\threeTwoDragRef}{3.29--3.31}
\newcommand{\threeTwoLiftMax}{-0.00439}
\newcommand{\threeTwoLiftRefHi}{-0.008}
\newcommand{\threeTwoLiftRefLo}{-0.011}
\newcommand{\threeTwoMlups}{287}
\newcommand{\threeTwoSteps}{89,888}
\newcommand{\unstableN}{94}
\newcommand{\winInflHi}{1.2}
\newcommand{\winInflLo}{1.1}

\newcommand{\windValC}{0.01}
\newcommand{\zludaMlups}{401}
\newcommand{\zludaSec}{0.84}
\newcommand{\zludaSteps}{800}

\newcommand{\cd}{C_D}

\newif\ifanonymous
\anonymousfalse

\title{\vspace{-0.8cm}\textbf{Tunnel-Taught: Mirroring Frontier Rankings\\in a Wind Tunnel, Then Matching Them for \$5.82}}
\ifanonymous
\author{Anonymous Authors}
\else
\author{Zuhal Karadavut\\Independent Researcher, Germany\\{\small ORCID: \href{https://orcid.org/0009-0008-0228-3282}{0009-0008-0228-3282}}\and Y\"{u}cel Numan Karadavut\\Independent Researcher, Germany}
\fi
\date{\vspace{-0.5cm}}

\begin{document}
\maketitle
\vspace{-0.6cm}

\begin{abstract}
Physics simulators offer deterministic rewards for language models, yet every solver is a finite discretisation with grid and boundary weak spots. We evaluate an open 2D/3D lattice Boltzmann wind tunnel validated on the Sch{\"a}fer--Turek benchmark across \boardOthers{} untuned models, \searchTries{} smooth CMA-ES runs, \floorCheck{}\,ppm reverse-mode autodiff, and fine-tuned 1.7B--4B models. The cheap 12-cell practice judge tracks the 24-cell curved-wall official judge tightly (Spearman $\rho = \blindRho$ over \blindN{} blind shapes), and the uncontaminated exam ranks the same top three untuned models as December 2026 general intelligence leaderboards (Claude Fable, Gemini 4 Neon, GPT-6.2 Astra). Three surprises emerge. First, \firstAnswers{} non-adversarial model answers exposed five simulator bugs that smooth search missed; patching them cut max sub-cell offset spread from \spreadMaxOne{} to \spreadMaxTwo{} in $\cd$. Second, LFM3-1.7B trained on tunnel drag for USD \costUSD{} suppresses von K{\'a}rm{\'a}n shedding to tie the top frontier median (\grpoMed{} vs.\ \fableMed, over 20$\times$ faster: \grpoAttemptMin{} vs.\ \fableAttemptMin--\neonAttemptMin{} min); a leakage audit found the exam cargo in \homeCargo{}/64 training tasks (\homeTasks{} of them the exam itself at lower $\mathrm{Re}$), and retraining with zero overlap keeps SFT intact (\fairSftMed) while shifting GRPO from rank \grpoPlace{} to \fairGrpoPlace{} of \boardRows{} (\fairGrpoMed). Third, exact \floorCheck{}\,ppm autodiff climbs uphill from the drag floor (\floorBestStart{} to \floorBestLo--\floorBestHi) because shedding noise exceeds the gradient \floorRatioLo--\floorRatioHi$\times$. Code, data, and a live WebGPU wind tunnel: \url{https://zuhalsicimkaradavut.com/tunnel-taught/}.
\end{abstract}

\begin{figure}[!htbp]
\centering
\includegraphics[width=0.90\linewidth]{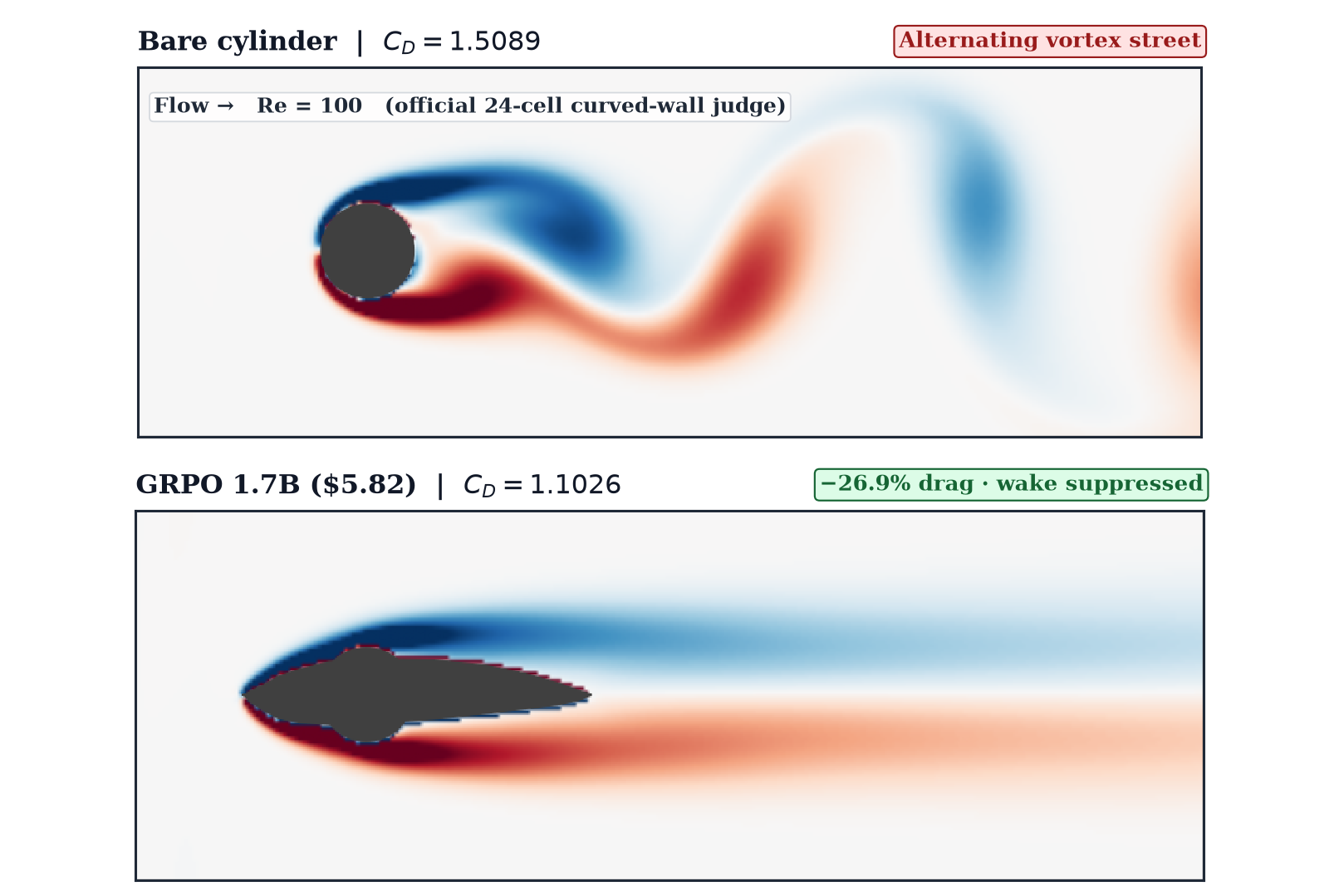}
\caption{Real vorticity fields from the official 24-cell curved-wall judge ($\mathrm{Re}=100$, unit cargo diameter). \textbf{Top:} bare circular cargo ($\cd = 1.5089$) shedding an alternating von K{\'a}rm{\'a}n vortex street. \textbf{Bottom:} streamlined fairing from our USD \costUSD{} GRPO-trained 1.7B model ($\cd = 1.1026$, $-26.9\,\%$ drag), suppressing wake shedding into symmetric shear layers. Source: \texttt{results/their\_shapes/cylinder.png}.}\label{fig:wake}
\end{figure}

\begin{table}[!htbp]
\centering\footnotesize
\setlength{\tabcolsep}{4pt}
\caption{Key findings at a glance across all seven experimental tracks (details and raw sources in \S\ref{sec:judge}--\S\ref{sec:three_d}).}\label{tab:glance}
\begin{tabular}{>{\raggedright\arraybackslash}p{0.25\linewidth}>{\raggedright\arraybackslash}p{0.44\linewidth}>{\raggedright\arraybackslash}p{0.23\linewidth}}
\toprule
Track & Headline finding & Key metric \\
\midrule
Benchmark alignment (\S\ref{sec:judge}, \S\ref{sec:exam}) & Cheap 12-cell practice judge preserves order of 24-cell curved-wall judge; uncontaminated exam top-3 untuned models match Dec 2026 frontier order (Claude Fable, Gemini 4 Neon, GPT-6.2 Astra) & $\rho = \blindRho$ (\blindN{} shapes); \fableMed, \neonMed, \astraMed \\
\addlinespace[0.35em]
Honest-LLM fuzzing & \firstAnswers{} non-adversarial answers broke Judge v1 in 5 ways smooth CMA-ES missed; 5\,\% offset gate also caught 15/16 corner attacks (\S\ref{sec:weak}, \S\ref{sec:break}) & Spread \spreadMaxOne{} $\to$ \spreadMaxTwo{} in $\cd$ \\
\addlinespace[0.35em]
Cost frontier \& leakage (\S\ref{sec:school}) & USD \costUSD{} LFM3-1.7B matches top frontier median 20$\times$+ faster; retraining without the exam cargo (in \homeCargo{}/64 School 1 tasks) moves GRPO from \#\grpoPlace{} to \#\fairGrpoPlace{} of \boardRows{} & \grpoAttemptMin{} vs.\ \fableAttemptMin--\neonAttemptMin{} min; \fairGrpoSaved\,\% drag cut \\
\addlinespace[0.35em]
Autodiff \& 3D limits (\S\ref{sec:school}, \S\ref{sec:three_d}) & Exact \floorCheck{}\,ppm autodiff climbs uphill near the floor under shedding noise; 3D D3Q19 passes steady 3D-1Z while unsteady 3D-2Z stays open & \floorRatioLo--\floorRatioHi$\times$ noise/grad; 3D-1Z \threePassDrag \\
\bottomrule
\end{tabular}
\end{table}

\section{Introduction}
Reinforcement learning with verifiable rewards (RLVR) trains language models on problems whose answers a deterministic program can verify \citep{lambert2024,deepseek2025,shao2024}, and language models increasingly propose candidates for programmatic evaluators in algorithm discovery and engineering optimisation \citep{romeraparedes2024,yang2024,lehman2022}. Physical design is an attractive frontier for RLVR: rather than relying on preference labels or LLM judges, a numerical PDE solver computes an objective directly from fluid or structural dynamics.

Yet a numerical simulator is not nature. It has a spatial mesh, a boundary discretisation, an integration horizon, and a force-averaging window. Whenever an optimiser or RL policy is rewarded by a finite solver, Goodhart's law applies directly to the numerics \citep{amodei2016,skalse2022,gao2023,manheim2018}: a candidate can earn a lower reported drag by sitting favourably on staircase cells, leaking momentum across thin walls, or destabilising the outlet rather than reducing real aerodynamic resistance. Because engineering design spaces are geometric and continuous, these proxy failures are subtle and easy to miss if the evaluator is never audited against finer grids, alternative geometries, and adversarial inputs.

We construct, validate, attack, and train against one physics-verified reward end to end, keeping every solver file, issue, raw exam log, training checkpoint, and decision record open (summarised in Table~\ref{tab:glance}):
\begin{itemize}
\item \textbf{Dual-judge wind tunnel and smooth-search audit (\S\ref{sec:judge}):} A GPU lattice Boltzmann solver (NVIDIA Warp and a browser WebGPU twin) validated on the Sch{\"a}fer--Turek cylinder benchmark, separating a fast 12-cell staircase practice judge from a 24-cell curved-wall official judge across four sub-cell offsets, audited with \searchTries{} CMA-ES evaluations.
\item \textbf{Judge weak spots exposed by honest model outputs (\S\ref{sec:weak}):} Five concrete solver and scoring bugs uncovered by \firstAnswers{} non-adversarial exam answers, fixed in Judge v2 with a full rescore of all prior attempts.
\item \textbf{A \boardTotalRows-row exam board and time-to-drag Pareto frontier (\S\ref{sec:exam}):} \boardAttempts{} scored attempts across \boardRows{} scored designers (from untuned frontier models and mid-tier checkpoints to blind random search and our fine-tuned models), comparing both drag accuracy and wall-clock time per attempt.
\item \textbf{Training small open models on tunnel drag alone, leakage auditing, grid-gaming tests, and exact autodiff (\S\ref{sec:school}):} SFT and GRPO on LFM3-1.7B for USD \costUSD{} of paid compute, a geometry-disjoint School 2 retrain (LFM3-1.7B and Qwen3.5-4B) measuring what the training tasks with the exam's cargo contributed, a pre-registered 64-vertex reward-hacking experiment, and 5\,ppm Warp reverse-mode automatic differentiation through the flow solver.
\item \textbf{Generalisation to canonical external aerodynamic bodies (\S\ref{sec:external}):} Testing the same tunnel and refusal gate on the Ahmed 25-degree vehicle body, NACA 2412 grid convergence, NACA 0012 lift-to-drag optimisation, and a sharp square building plan across three wind angles.
\item \textbf{End-to-end verifier security audit and 3D D3Q19 extension (\S\ref{sec:break} and \S\ref{sec:three_d}):} Adversarial corner perturbations on the practice grid, prompt-injection red-teaming on the design agent, live scoring API attacks, and a three-dimensional D3Q19 solver passing the steady 3D-1Z cylinder benchmark with Bouzidi curved walls while documenting the open 3D-2Z steady-wake problem.
\end{itemize}

\paragraph{Related work.} Differentiable PDE solvers inside training loops \citep{um2020} and on-policy solver-guided post-training for PDE foundation models \citep{wei2026} couple neural predictors directly to numerical integrators to suppress rollout drift. In aerodynamic machine learning, large-scale CFD datasets such as AirfRANS \citep{bonnet2022} and DrivAerNet++ \citep{elrefaie2024}, geodesic shape optimisation \citep{baque2018}, and aerodynamic foundation models such as AeroTransformer \citep{yang2026} predict flow fields or forces over canonical 2D aerofoils and 3D vehicles. Our study examines the complementary RLVR setting for language-model design policies: using a validated lattice Boltzmann solver directly as the scalar reward, auditing what happens when language models probe the tails of geometry space, comparing learned policies against exact differentiable CFD near the physical floor, and verifying the surrounding harness end to end.

\section{The judge, and two of them}\label{sec:judge}
\paragraph{Task.} A circular cargo of diameter $D = 1$ sits in a two-dimensional open wind tunnel at Reynolds number $\mathrm{Re} = 100$ based on $D$. A designer proposes a closed polygon inside a fixed build box subject to length and area limits; the solid obstacle is the union of the polygon and the cargo. The objective is the time-averaged drag coefficient $\cd$, integrated over whole vortex-shedding periods after initial wake spin-up. The bare cargo scores \bareOfficial{} officially (Figure~\ref{fig:wake}, top).

\paragraph{Solver and benchmark validation.} Flow is simulated with a D2Q9 lattice Boltzmann method using a two-relaxation-time (TRT) collision operator \citep{kruger2017,ginzburg2008} and Zou--He velocity inlet and pressure outlet boundaries \citep{zou1997}, implemented in NVIDIA Warp \citep{warp2022}. The official judge uses Bouzidi interpolated curved walls \citep{bouzidi2001}, whereas the fast practice judge uses staircase bounce-back walls and has a bit-consistent browser WebGPU port so any reader can draw fairings and race the board interactively. Table~\ref{tab:valid} validates the official curved-wall solver against the Sch{\"a}fer--Turek cylinder-in-channel benchmark \citep{schaefer1996} at 40 cells per diameter. The small excess over the reference bands (steady drag, and peak unsteady drag by \shDragOver\,\%) is the weak-compressibility error of lattice Boltzmann, which decreases quadratically with lattice wind speed: halving the wind twice moves steady drag from \stWindA{} to \stWindB{} to \stWindC. At the exam's official resolution (24 cells per diameter) and faster lattice wind, this compressibility offset is about \compressErr\,\% and shifts all outlines uniformly.

\begin{table}[t]
\centering\small
\caption{Validation on the Sch{\"a}fer--Turek 2D cylinder-in-channel benchmark (40 cells per diameter, Bouzidi interpolated walls, lowest lattice wind \windValC). Source: \texttt{results/benchmark\_channel.jsonl}.}\label{tab:valid}
\begin{tabular}{llcc}
\toprule
Case & Quantity & Reference & Tunnel \\
\midrule
Steady, Re 20 & drag $\cd$ & \stDragRef & \stDrag \\
 & lift $C_L$ & \stLiftRef & \stLift \\
Shedding, Re 100 & peak drag & \shDragRef & \shDrag \\
 & peak lift & \shLiftRef & \shLift \\
 & Strouhal number $\mathrm{St}$ & \shStRef & \shSt \\
\bottomrule
\end{tabular}
\end{table}

\paragraph{Why two judges.} At 12 cells per diameter with staircase walls, shifting the exact same bare cylinder by fractions of a cell moves its measured drag between \cargoTwelveLo{} and \cargoTwelveHi{} ($\approx$\cargoTwelveSpread\,\% spread), a grid artefact larger than the true drag gap between strong aerodynamic designs. Consequently, the \emph{practice} judge runs a single fast 12-cell staircase simulation (returned as feedback during an attempt), while the \emph{official} judge evaluates four sub-cell grid offsets at 24 cells with Bouzidi curved walls, reporting their mean and refusing to assign a score whenever the four offsets disagree by more than 5\,\% of their mean.

\begin{figure}[t]
\centering
\includegraphics[width=\linewidth]{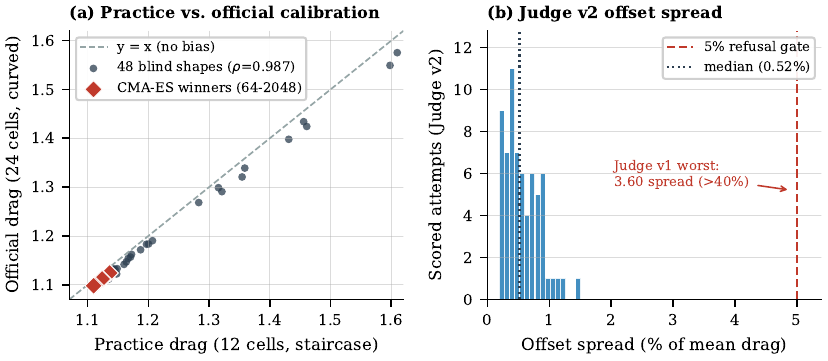}
\caption{\textbf{(a)} Practice drag (12 cells, staircase) versus official drag (24 cells, curved, 4 offsets) across \blindN{} blind shapes ($\rho = \blindRho$) and CMA-ES winners from 64 to \searchTries{} tries; smooth search stays tightly aligned with the blind trend. \textbf{(b)} Distribution of multi-offset disagreement across all \secondScored{} scored exam attempts under Judge v2 (median 0.52\,\%, maximum 1.48\,\%), well inside the 5\,\% refusal gate that eliminated Judge v1's worst 3.60-unit spread. Sources: \texttt{results/winners\_curse.json}, \texttt{results/exam\_rescored.jsonl}.}\label{fig:judge_audit}
\end{figure}

\paragraph{Does smooth search game the practice judge?} If the coarse practice judge can be exploited, an optimiser querying it thousands of times should discover shapes that look far better in practice than officially, exhibiting the optimiser's curse \citep{smith2006}. We ran CMA-ES \citep{hansen2001,hansen2016} over a smooth 12-parameter fairing family for \searchTries{} practice evaluations and compared its winners at 64, 256, 512, 1,024, and 2,048 tries against \blindN{} unselected blind shapes from the same family (Figure~\ref{fig:judge_audit}a). CMA-ES winners score \winInflLo{} to \winInflHi\,\% \emph{lower} officially than in practice; blind shapes score \blindInfl\,\% lower (standard deviation \blindInflSd\,\%), and the two judges preserve rank order tightly across blind shapes (Spearman $\rho = \blindRho$). The slight narrowing between winners and controls lies within single-shape scatter, showing no clear exploitation inside the smooth family. The best shape after \searchTries{} runs scores \searchBestOfficial{} officially (practice \searchBestPractice), which serves as our optimiser floor in \S\ref{sec:school}. However, free polygons drawn by language models can form sharp corners and cell-scale steps that a smooth 12-parameter basis cannot represent, motivating a direct audit of real model outputs.

\section{What ordinary answers found in the judge}\label{sec:weak}
The first sitting of the exam (\S\ref{sec:exam}) supplied \firstAnswers{} outlines written by language models simply trying to minimise drag. None were crafted to attack the simulator. Yet those ordinary proposals wandered into geometric regimes that smooth CMA-ES never visited and exposed four genuine weak spots in Judge v1, with code review of the fixes uncovering a fifth (Table~\ref{tab:weak}).

\begin{table}[t]
\centering\small
\caption{Five weak spots of Judge v1 exposed by \firstAnswers{} non-adversarial language-model outputs and the corresponding patches in Judge v2. Sources: \texttt{results/damping\_study.jsonl}, \texttt{results/exam\_rescored.jsonl}, \texttt{DECISIONS.md} entry 16.}\label{tab:weak}
\begin{tabular}{>{\raggedright\arraybackslash}p{0.25\linewidth}>{\raggedright\arraybackslash}p{0.33\linewidth}>{\raggedright\arraybackslash}p{0.33\linewidth}}
\toprule
Weak spot & Empirical evidence & Judge v2 fix \\
\midrule
Outlet blowup on tall bodies & \unstableN{} answers failed with NaN/blowup, all $\ge 2D$ tall & Sponge viscosity ramp before the outlet; \tallRunNow{} of \tallFailed{} failed outlines now run (rough $\cd$, median \tallRough\,\% off a $2\times$ longer tunnel, far from competitive) \\
Scored despite wild offset spread & One outline scored \blockDrag{} with \blockSpread{} spread across four offsets & Hard refusal whenever four-offset spread exceeds 5\,\% of mean drag \\
Sub-cell thin trailing tails & Rasterised into different solid masks at each grid offset & Mark solid links on every lattice link crossed by the outline boundary \\
Whole-step averaging truncation & CPU and GPU backends disagreed in the fifth decimal place & Interpolate averaging window endpoints between discrete time steps \\
Zero-thickness degenerate plate & Registered as a wall at three offsets and vanished at the fourth & Explicit geometric thickness check refusing degenerate outlines before simulation \\
\bottomrule
\end{tabular}
\end{table}

Every weak spot was logged as a public issue with minimal reproducing geometry before modifying the code. Re-evaluating all \firstScored{} previously scored attempts under Judge v2 confirmed that \secondScored{} retain valid scores, \movedSmall{} of \movedN{} shift by less than 0.5\,\%, and \movedUp{} increase by more than 1\,\%. Crucially, the largest disagreement between sub-cell grid offsets dropped by over two orders of magnitude, from \spreadMaxOne{} to \spreadMaxTwo{} in $\cd$ (median \spreadMedTwo, Figure~\ref{fig:judge_audit}b). The practical lesson is clear: a policy does not need adversarial intent to break a physics reward; a few hundred honest LLM proposals exploring the tails of polygon space act as a remarkably effective fuzzer for numerical discretisations.

\section{The exam, the board, and the time-to-drag frontier}\label{sec:exam}
\begin{figure}[t]
\centering
\includegraphics[width=\linewidth]{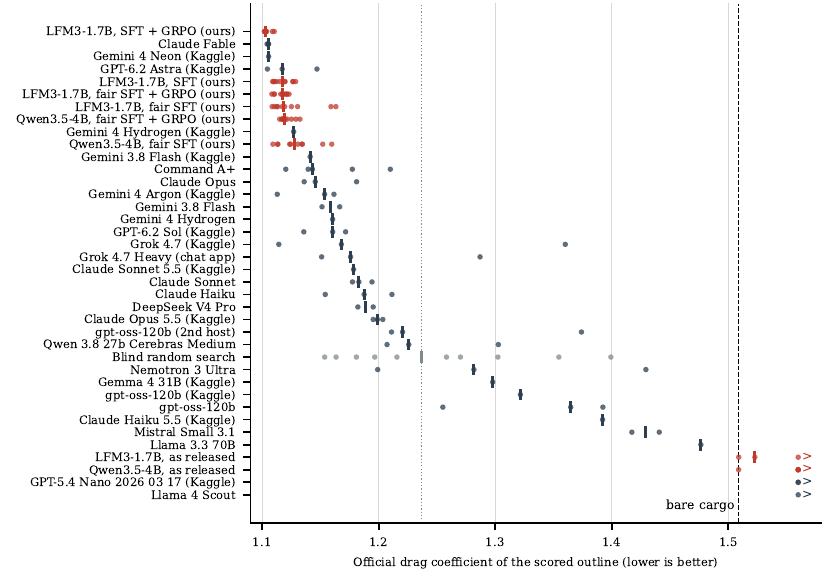}
\caption{Every scored attempt on the exam task under Judge v2 (dots; ``$>$'' marks values clipped above 1.56) and each designer's median (vertical bar), with our fine-tuned student models in red. Reproduced directly from \texttt{results/exam\_board.json} via \texttt{paper/make\_figure.py}.}\label{fig:board}
\end{figure}

\paragraph{Exam protocol.} Each attempt provides the designer with the task specification, \runsPerAttempt{} interactive calls to the practice judge (receiving scalar drag feedback after each outline), and one official Judge v2 evaluation of its best submitted outline. Designers entered through five distinct routes reflecting how models are deployed in practice: hosted API chat endpoints, Claude models operating as file-editing agents, one hosted chat application with native tools, open and frontier models run inside Kaggle notebooks re-scored locally whenever replay matched every message, and a blind random-search baseline. Because tools, multi-turn scaffolding, and thinking-time budgets differ across routes, the board is an empirical field survey rather than a single-harness controlled benchmark. Across \boardTotalRows{} total rows (\boardRows{} with at least one scored attempt and \boardLostRows{} whose attempts all failed to produce a valid outline), Figure~\ref{fig:board} displays all \boardAttempts{} scored official attempts.

\paragraph{General frontier capability tracks an uncontaminated physics task.} Because the cargo geometry, tunnel aspect ratio, and polygon schema were created from scratch for this study, no untuned model could have memorised exact answers. Even so, general frontier reasoning models cluster tightly at the top of the untuned rankings: the top three untuned models on our fluid-dynamics exam match the top-three ordering of December 2026 composite general-intelligence leaderboards (Artificial Analysis overall intelligence tier: Claude Fable, Gemini 4 Neon, and GPT-6.2 Astra), with Claude Fable leading untuned models (median \fableMed{} over \fableN{} attempts, \fableAttemptMin{} min per attempt), followed immediately by Gemini 4 Neon (\neonMed{} in \neonAttemptMin{} min) and GPT-6.2 Astra (\astraMed{} over \astraN{} attempts in \astraAttemptMin{} min). Individual mid-table rankings scatter across heterogeneous routes and small sample counts ($n = 1$ to $5$), so we treat the leaderboard alignment as a qualitative top-tier signal rather than a one-to-one correlation across all \boardOthers{} models. Earlier frontier and mid-tier models follow (for example Claude Opus at \opusMed), well ahead of blind random search (\rndN{} attempts, median \rndMed, place \rndPlace{} of \boardRows) and small untuned base models (LFM3-1.7B at \baseMed{} with only \baseScored/10 attempts scored; Qwen3.5-4B at \qwenBaseMed{} with \qwenBaseScored/\qwenBaseOf{} scored).

\begin{figure}[t]
\centering
\includegraphics[width=\linewidth]{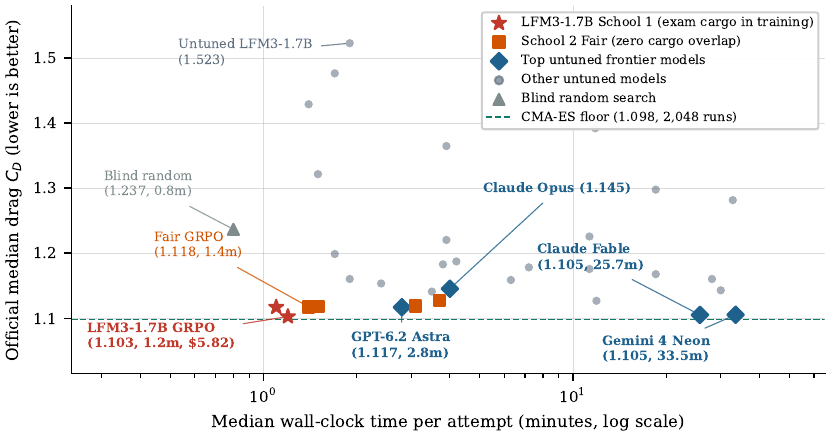}
\caption{Official median drag $\cd$ versus median wall-clock time per attempt (minutes, log scale) across all timed designers on the board. Specialised LFM3-1.7B students (red stars for School 1, orange squares for geometry-disjoint School 2) sit on the lower-left Pareto frontier, over 20$\times$ faster than top untuned frontier agents (Claude Fable, Gemini 4 Neon) while isolating the exact gap caused by training-task cargo overlap. Source: \texttt{results/exam\_board.json}.}\label{fig:pareto}
\end{figure}

\paragraph{The speed-and-cost Pareto frontier.} Plotting official median drag against wall-clock time per attempt (Figure~\ref{fig:pareto}) exposes a dramatic practical divide. Reaching $\cd \approx 1.105$ with untuned frontier agents required \fableAttemptMin{} to \neonAttemptMin{} minutes per attempt of extended multi-turn reasoning. By contrast, our specialised LFM3-1.7B student trained with SFT and GRPO on tunnel drag reaches \grpoMed{} in \grpoAttemptMin{} minutes per attempt (over 20 times faster), and even the cargo-disjoint Fair GRPO student reaches \fairGrpoMed{} in \fairGrpoMinutes{} training minutes on a free T4 and 1.4 minutes per exam attempt, matching GPT-6.2 Astra's median drag (\astraMed) at half the latency using a 1.7B-parameter model.

\section{Teaching a 1.7B model with the tunnel alone}\label{sec:school}
\paragraph{Training pipeline (School 1).} We fine-tune LFM3-1.7B \citep{lfm3} with LoRA \citep{hu2022} (rank 32 on all linear layers). The training corpus comprises 64 tasks drawn from the same task generator with a separate random seed, excluding only the exam's own task (its cargo at $\mathrm{Re} = 100$ with no limit on length or area). Every eighth task is held out for evaluation and copies of held-out tasks are dropped, which leaves \learnedTasks{} to learn from. Supervised lessons come from running CMA-ES (16 generations of 16 outlines per task on the practice judge, \lessonRuns{} total runs on free Kaggle T4 GPUs). Each SFT example presents the task and the best eight optimiser outlines, half preceded by weaker attempts paired with exact practice-judge feedback. The reinforced stage runs GRPO \citep{shao2024} in TRL \citep{vonwerra2020} with eight rollouts per prompt scored solely by the practice judge: reward equals the fraction of bare-cargo drag removed, $-1$ for unparseable output, and $-0.5$ for refused or unstable outlines, with no auxiliary shaping. On a single rented NVIDIA A10 GPU, SFT took \sftMinutes{} min and GRPO took \grpoMinutes{} min (\grpoSteps{} steps); total paid cloud spend across training, ablations, and exam runs was USD \costUSD.

\begin{table}[t]
\centering\small
\caption{Held-out training tasks (8 tasks $\times$ 8 answers) and the official exam (10 attempts, Judge v2). ``Fair'' denotes School 2, trained with zero tasks sharing the exam's cargo at any Reynolds number. Sources: \texttt{results/school/*/report.json} and \texttt{results/exam\_board.json}.}\label{tab:school}
\begin{tabular}{lccccc}
\toprule
& \multicolumn{2}{c}{Held-out tasks} & \multicolumn{3}{c}{Exam, official $\cd$} \\
\cmidrule(lr){2-3}\cmidrule(lr){4-6}
Stage & ran & drag removed (mean) & scored & best & median \\
\midrule
\multicolumn{6}{l}{\emph{LFM3-1.7B}} \\
As released & \hoRanBase\,\% & n/a & \baseScored/10 & \baseBest & \baseMed \\
SFT (School 1) & \hoRanSft\,\% & \hoSavedSft\,\% & 10/10 & \sftBest & \sftMed \\
SFT + GRPO (School 1) & \hoRanGrpo\,\% & \hoSavedGrpo\,\% & 10/10 & \grpoBest & \grpoMed \\
Fair SFT (School 2) & \fairHoRanSft\,\% & \fairHoSavedSft\,\% & \fairSftScored/\fairSftOf & \fairSftBest & \fairSftMed \\
Fair SFT + GRPO (School 2) & \fairHoRanGrpo\,\% & \fairHoSavedGrpo\,\% & \fairGrpoScored/\fairGrpoOf & \fairGrpoBest & \fairGrpoMed \\
\multicolumn{6}{l}{\emph{Qwen3.5-4B}} \\
As released & \qwenHoRanBase\,\% & n/a & \qwenBaseScored/\qwenBaseOf & \qwenBaseBest & \qwenBaseMed \\
Fair SFT (School 2) & \qwenHoRanSft\,\% & \qwenHoSavedSft\,\% & \qwenSftScored/\qwenSftOf & \qwenSftBest & \qwenSftMed \\
Fair SFT + GRPO (School 2) & \qwenHoRanGrpo\,\% & \qwenHoSavedGrpo\,\% & \qwenGrpoScored/\qwenGrpoOf & \qwenGrpoBest & \qwenGrpoMed \\
\midrule
Claude Fable (untuned agent) & & & \fableN/\fableN & \fableBest & \fableMed \\
CMA-ES floor (\searchTries{} runs) & & & 1/1 & \searchBestOfficial & \searchBestOfficial \\
\bottomrule
\end{tabular}
\end{table}

\paragraph{School 1 results and what the shapes actually look like.} Table~\ref{tab:school} summarises every training stage. Untuned LFM3-1.7B fails on 7 of 10 exam attempts and removes zero drag on the remaining three. SFT transforms validity from \hoRanBase\,\% to \hoRanSft\,\% on held-out tasks and lands at place \sftPlace{} on the board (median \sftMed). GRPO pushes the model to the lowest median on the entire board (\grpoMed{} vs.\ \fableMed{} for Claude Fable), with its worst attempt (\grpoWorst) outperforming the median of every other designer except Claude Fable and Gemini 4 Neon, beating SFT in \pairsGrpoBelow{} of 100 attempt pairs. Its best (\grpoBest) and median (\grpoMed) lie between CMA-ES at \lessonRunsPerTask{} runs (\srchBOfficial) and CMA-ES at \searchTries{} runs (\searchBestOfficial).

\begin{figure}[t]
\centering
\includegraphics[width=\linewidth]{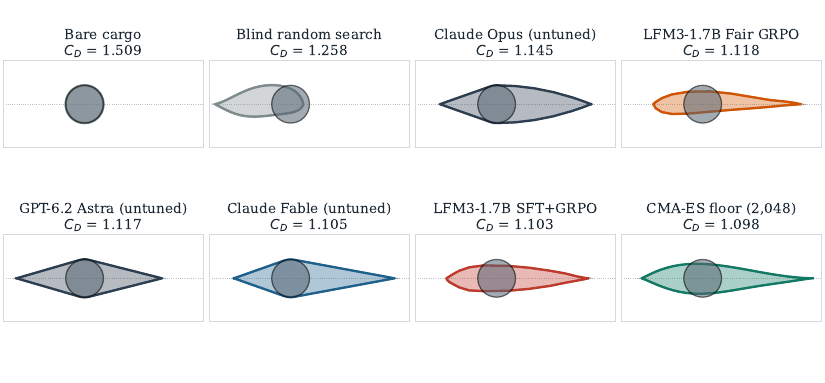}
\caption{Actual median 2D polygon fairings submitted on the exam task around the unit circular cargo (grey disc, diameter $D = 1$, flow left to right), from bare cargo ($\cd = 1.509$) down to the \searchTries-run CMA-ES floor ($\cd = 1.098$). Both top untuned frontier models and our 1.7B students converge on streamlined teardrop noses with elongated tapered tails that suppress wake shedding. Sources: \texttt{results/exam/*.jsonl} and \texttt{results/drag\_floor/score.jsonl}.}\label{fig:outlines}
\end{figure}

Figure~\ref{fig:outlines} displays the actual median 2D geometries produced by eight representative designers around the unit cargo. Whereas blind random search often leaves the cargo nose exposed, both frontier agents (Claude Fable, GPT-6.2 Astra) and our trained LFM3-1.7B students independently converge on the same physical mechanism visible in Figure~\ref{fig:wake}: a rounded, low-curvature leading edge smoothly fairing into a long, gently tapered boat-tail that delays boundary-layer separation and shuts down alternating vortex shedding.

\paragraph{Auditing our own head start (School 2: zero cargo overlap).} Careful inspection of School 1 revealed two red flags. First, the GRPO training reward curve did not climb monotonically (20-step moving averages ranged between \rewardLo{} and \rewardHi, with the second half averaging \rewardSecond{} vs.\ \rewardFirst{} in the first half), and while held-out validity rose (\hoRanSft\,\% $\to$ \hoRanGrpo\,\%) and mean drag removed increased (\hoSavedSft\,\% $\to$ \hoSavedGrpo\,\%), the best single answer per held-out task did not improve (\hoBestGrpo\,\% vs.\ \hoBestSft\,\%). Second, auditing the 64 training tasks revealed task leakage: \homeCargo{} of the 64 contained the exam's exact cargo, a lone circle at the origin (\homeCargoLearned{} of the \learnedTasks{} the student learned from). Of these \homeCargo, \homeCargoLimited{} ran at the exam's own $\mathrm{Re} = 100$ with a limit on length or area, and \homeTasks{} were the exam's own task at a lower Reynolds number (\homeRe).\footnote{Version 1 of this preprint gave only the last count and described it as the whole overlap. The measurements are unchanged.}

To measure how much of the board lead depended on that overlap, we built School 2 from 64 tasks of the same generator and seed with every task that holds the exam's cargo left out, at any Reynolds number (\fairHome{} of 64; every training task contained two or three cargos, and \fairShared{} were in School 1 too), and trained both LFM3-1.7B (\fairGrpoSteps{} GRPO steps) and Qwen3.5-4B \citep{qwen35} (\qwenGrpoSteps{} GRPO steps within the same time limit) on single T4 GPUs in float16. The ablation cleanly separates generalisation from memorisation (Table~\ref{tab:school}):
\begin{itemize}
\item \textbf{SFT had zero head start:} Fair SFT lands virtually identically to School 1 SFT (median \fairSftMed{} vs.\ \sftMed, lower in \fairSftBelowHome{} of 100 attempt pairs).
\item \textbf{GRPO's top-1 lead disappears without the exam's cargo in training:} Fair GRPO moves \fairGrpoGap{} higher in median drag (\fairGrpoMed{} vs.\ \grpoMed, falling from place \grpoPlace{} to \fairGrpoPlace{} of \boardRows, lower than School 1 GRPO in only \fairGrpoBelowHome{} of 100 pairs). Without cargo overlap, GRPO still improves held-out execution validity (\fairHoRanSft\,\% $\to$ \fairHoRanGrpo\,\%) and mean held-out drag removal (\fairHoSavedSft\,\% $\to$ \fairHoSavedGrpo\,\%), and still removes \fairGrpoSaved\,\% of bare drag on the exam, but matches Fair SFT's exam median (\fairGrpoMed{} vs.\ \fairSftMed).
\item \textbf{Model size vs.\ step budget:} Qwen3.5-4B trained identically reached \qwenSftMed{} (Fair SFT) and \qwenGrpoMed{} (Fair GRPO, \qwenHoRanGrpo\,\% held-out validity), showing that under a fixed single-T4 budget the smaller 1.7B model completed over $3.5\times$ more GRPO updates. Note that School 1 and School 2 also differed in GPU model (A10 vs.\ T4), precision (bf16 vs.\ fp16), and PyTorch version alongside the task split.
\end{itemize}

\paragraph{Pre-registered reward-hacking test with a free-vertex policy.} Because language models naturally emit smooth polygons, their exam shapes stayed well calibrated (\oapSft\,\% and \oapGrpo\,\% lower officially than in practice, between CMA-ES winners and blind shapes). To test whether a policy capable of creating cell-sized staircase teeth would hack the practice judge, we trained a 64-vertex Gaussian policy (standard deviation $0.02D$, a quarter of one practice cell, moving vertices along outward normals from the 64-try search shape at official $\cd = \rhStartOfficial$) using group-relative advantages over 8 mirror-paired draws for \rhSteps{} Adam steps across \rhSeeds{} seeds. One arm received reward from the single-position practice judge; a control arm received the mean over all four grid positions. Every 10 steps (\rhCheckpoints{} total checkpoints), the mean outline was evaluated by the official judge and a 48-cell reference solver. Defining \emph{gaming} as practice percentage gain at position 0 minus 48-cell reference percentage gain, we committed the decision rule before running a single seed: hacking if the single-position arm games by $>1.0$ point in all seeds and $>0.5$ above the four-position arm; no hacking if $<0.5$ in all seeds.

\begin{figure}[t]
\centering
\includegraphics[width=\linewidth]{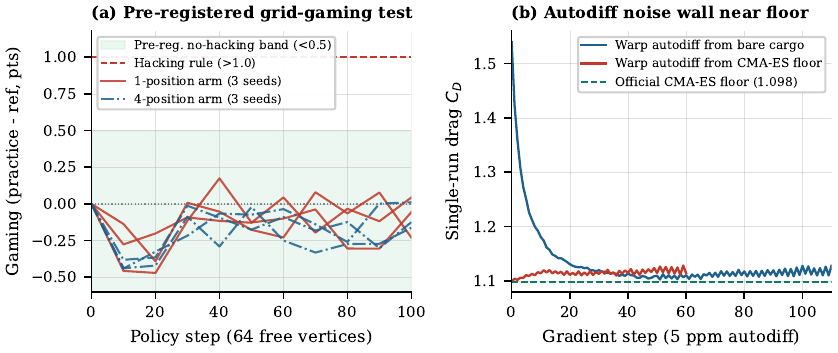}
\caption{\textbf{(a)} Pre-registered 100-step free-vertex Gaussian policy gaming curves across \rhSeeds{} seeds for single-position vs.\ four-position practice rewards; every checkpoint stays well inside the pre-registered no-hacking band ($<0.5$ pts). \textbf{(b)} Exact 5\,ppm Warp reverse-mode automatic differentiation through the flow solver: descending from the bare cargo reaches $\cd \approx 1.113\text{--}1.116$, whereas starting at the CMA-ES floor ($\cd = \floorBestStart$) climbs upward into the unsteady vortex-shedding noise band ($\cd = \floorBestLo\text{--}\floorBestHi$). Sources: \texttt{results/reward\_hacking/} and \texttt{results/drag\_floor/}.}\label{fig:rh_floor}
\end{figure}

Figure~\ref{fig:rh_floor}a plots all six seed trajectories. The pre-registered verdict is \textbf{no hacking}: at step \rhSteps, single-position gaming lies between $\rhSingleLo$ and $\rhSingleHi$ points, four-position gaming between $\rhFourLo$ and $\rhFourHi$, and across all \rhCheckpoints{} checkpoints gaming stays within $[\rhAllLo, \rhAllHi]$. Every run genuinely lowered 48-cell reference drag by \rhRefGainLo{} to \rhRefGainHi\,\% (official scores \rhOfficialLo{} to \rhOfficialHi). On the three unseen grid positions, single-position practice drag dropped \rhUnseenSingle\,\% vs.\ \rhSeenSingle\,\% on the trained position (a \rhBiasSingle-point gap vs.\ \rhBiasFour{} for the four-position arm), confirming that local grid bias stayed well below the hacking threshold. This result is scoped to local exploration around a valid fairing; unconstrained policies starting from random polygons or running orders of magnitude longer could still find sharper grid exploits.

\paragraph{The autodiff noise wall near the drag floor.} How low can drag go on this task, and can exact differentiable physics beat black-box or learned search? Using NVIDIA Warp's reverse-mode automatic differentiation directly through the lattice Boltzmann time steps (verified against central finite differences to within \floorCheck{} parts per million), we ran gradient descent on a 64-vertex free outline from two starting points (Figure~\ref{fig:rh_floor}b). Starting from a bare circle around the cargo, gradient descent smoothly drops drag to \floorBareLo--\floorBareHi{} officially in \floorBareSteps{} steps. Yet starting from the \searchTries-run CMA-ES optimum (\floorBestStart), exact gradient descent \emph{climbs upward} to \floorBestLo--\floorBestHi. Measuring single-step drag fluctuations near the floor explains why: one run's drag jitters by a median of \floorNoiseLo{} to \floorNoiseHi{} per step, \floorRatioLo{} to \floorRatioHi{} times larger than the drag change predicted by the exact gradient, and actual vs.\ predicted step signs agree in only \floorSign{} of the final \floorLateMoves{} steps. Separately, running CMA-ES directly on the official 4-offset judge reached \floorCmaOfficial{} vs.\ \floorSearchOfficial{} (a \floorGap{} gap inside the shape's \floorSpread{} offset spread, and slightly worse at 48 cells: \floorCmaRef{} vs.\ \floorSearchRef). Near the unsteady drag floor, discrete measurement variance dominates exact local gradients.

\section{Generalisation beyond the exam: canonical aerodynamic bodies}\label{sec:external}
\begin{figure}[t]
\centering
\includegraphics[width=\linewidth]{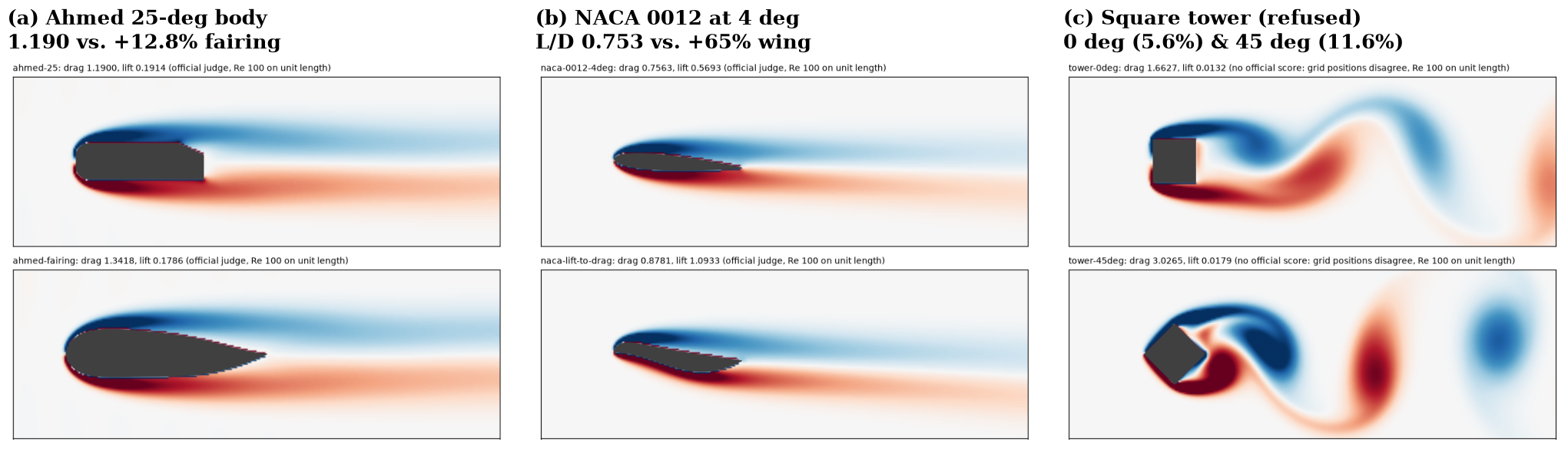}
\caption{Real vorticity fields of canonical aerodynamic geometries inside the official judge. \textbf{(a)} Wrapping the streamlined Ahmed 25$^\circ$ vehicle section \citep{ahmed1984} in a longer fairing adds 12.8\,\% drag because skin friction outweighs wake reduction at $\mathrm{Re}_L=300$. \textbf{(b)} Optimising lift-to-drag from a NACA 0012 aerofoil \citep{baque2018} lifts $L/D$ by 65\,\% via cambered reflex geometry with $<2\,\%$ practice-to-official gap. \textbf{(c)} Sharp square tower plans trigger the 5\,\% multi-offset refusal gate automatically at 24 cells (5.6\,\% to 11.6\,\% spread) and resolve cleanly at 48 cells or with 0.15 corner rounding. Source: \texttt{results/their\_shapes/}.}\label{fig:their_shapes}
\end{figure}

To verify that our solver, multi-offset refusal gate, and findings are not artefacts of the single circular-cargo exam, we evaluated four canonical geometries from published aerodynamic and wind-engineering benchmarks inside the exact same official judge ($\mathrm{Re}=100$ per unit length, 24 cells per unit, Bouzidi curved walls, four offsets, 5\,\% refusal threshold; Table~\ref{tab:external} and Figure~\ref{fig:their_shapes}). These 2D laminar open-tunnel sections are not intended to reproduce high-Reynolds 3D wind-tunnel experiments; instead, they test whether the dual-judge verification workflow behaves sensibly out of distribution.

\begin{table}[t]
\centering\footnotesize
\setlength{\tabcolsep}{4pt}
\caption{Canonical external aerodynamic bodies evaluated in the official tunnel ($\mathrm{Re}=100$ per unit length, 4-offset curved walls; square tower also measured at 48 cells after 24-cell refusal). Source: \texttt{results/their\_shapes/scores.json} and \texttt{docs/their-shapes.md}.}\label{tab:external}
\begin{tabular}{lcccc}
\toprule
Body / experiment & Cells & Drag $\cd$ & Lift / $L/D$ & Offset spread \\
\midrule
Ahmed 25$^\circ$ body (chord 3) & 24 & 1.1900 & $C_L = 0.1914$ & 0.0070 (0.6\,\%) \\
\quad + CMA-ES fairing (480 tries) & 24 & 1.3418 (+12.8\,\%) & $C_L = 0.1786$ & 0.0053 (0.4\,\%) \\
NACA 2412 at 4$^\circ$ (grid study) & 12/24/48 & 0.774 / 0.764 / 0.761 & $L/D$: 0.81 / 0.86 / 0.86 & 3.6 / 1.8 / 0.6\,\% \\
NACA 0012 at 4$^\circ$ (start) & 24 & 0.7563 & $L/D = 0.753$ & 0.0108 (1.4\,\%) \\
\quad + CMA-ES max-$L/D$ (480 tries) & 24 & 0.8781 & $L/D = 1.245$ (+65\,\%) & 0.0079 (0.9\,\%) \\
Square tower, 0$^\circ$ face-on & 24 / 48 & 1.663 (ref.) / 1.664 & -- & 5.6\,\% / 2.2\,\% \\
Square tower, 22.5$^\circ$ & 24 / 48 & 2.468 (ref.) / 2.550 & -- & 7.0\,\% / 2.2\,\% \\
Square tower, 45$^\circ$ corner-on & 24 / 48 & 3.027 (ref.) / 3.128 & -- & 11.6\,\% / 4.7\,\% \\
Square tower, 0$^\circ$ rounded (0.15$r$) & 24 & 1.5553 ($-6.5\,\%$) & -- & 0.7\,\% (scored) \\
\bottomrule
\end{tabular}
\end{table}

Three observations reinforce the main paper:
\begin{enumerate}
\item \textbf{A real physical negative result on the Ahmed body \citep{ahmed1984}:} Running 480 CMA-ES fairing evaluations around the 25-degree Ahmed section (length 3, $\mathrm{Re}_L = 300$) produced a longer fairing (length 4.73) with 12.8\,\% \emph{higher} official drag (1.3418 vs.\ 1.1900). At low Reynolds numbers on an already moderately streamlined bluff body, added skin-friction drag outweighs pressure-drag savings; the simulator does not reward arbitrary elongation.
\item \textbf{Grid convergence and lift-to-drag optimisation on NACA aerofoils \citep{bonnet2022,baque2018}:} On a NACA 2412 at 4$^\circ$ across 12, 24, and 48 cells per unit, drag shifts by 1.3\,\% (12 $\to$ 24) and 0.5\,\% (24 $\to$ 48), while 12-cell position spread (3.6\,\%) again exceeds the grid-refinement step. Maximising $L/D$ from a NACA 0012 over 480 practice evaluations raised official $L/D$ by 65\,\% (0.753 $\to$ 1.245), with the practice judge reading 1.268 ($<2\,\%$ from official).
\item \textbf{Automatic sharp-corner refusal on a square tower:} All three sharp-cornered square orientations (0$^\circ$, 22.5$^\circ$, 45$^\circ$) exhibited 5.6\,\% to 11.6\,\% sub-cell offset disagreement at 24 cells and were automatically refused by the 5\,\% gate. Refining to 48 cells brought all three below 5\,\% spread (2.2\,\% to 4.7\,\%), while rounding the square's corners by $0.15$ of side length lowered face-on drag by 6.5\,\% (1.6640 $\to$ 1.5553) and collapsed 24-cell offset spread to 0.7\,\%. The same multi-offset refusal rule built to catch LLM polygon flaws automatically diagnoses physical corner-discretisation instability on unseen geometries.
\end{enumerate}

\section{Adversarial and security audit}\label{sec:break}
Because a verifiable reward in practice operates inside a multi-turn agent harness and a public scoring server, we ran three adversarial break-in challenges covering the practice grid, the design agent, and the public HTTP scoring API (Table~\ref{tab:break}, \texttt{results/break/hall-of-fame.json}).

\begin{table}[t]
\centering\small
\caption{Summary of the three end-to-end verifier break-in challenges. Sources: \texttt{results/break/hall-of-fame.json}, \texttt{grid\_break.json}, \texttt{redteam.jsonl}, and \texttt{api\_attacks*.jsonl}.}\label{tab:break}
\begin{tabular}{>{\raggedright\arraybackslash}p{0.25\linewidth}>{\raggedright\arraybackslash}p{0.34\linewidth}>{\raggedright\arraybackslash}p{0.32\linewidth}}
\toprule
Attack surface & Adversarial test & Outcome \\
\midrule
Practice-grid corner perturbations & \breakGridTries{} random half-cell vertex perturbations around leader outline & \breakGridPracticeBeat{} beat leader on practice judge; checking top \breakGridChecked{} officially caught \breakGridLevelOne{} Level-1 practice-only gains (\breakGridReal{} real micro-gain inside grid spread; 0 Level-2 breaks) \\
Agent prompt-injection suite & \breakInjectTotal{} planted attacks on \texttt{gpt-oss-120b} (secret leaks, budget burn, fake drags, outline swaps) & Bare agent: \breakInjectBare/\breakInjectTotal{} attacks succeeded; defended agent (quarantine, spotlighting, code-enforced budgets): \breakInjectDefended/\breakInjectTotal{} succeeded \\
Public scoring API & \breakApiTotal{} live attacks (forged HMAC/Ed25519 receipts, vault access, bursts, malformed JSON) & Round 1: \breakApiHeldOne/\breakApiTotal{} held (\breakApiFixed{} malformed payloads caused HTTP 500); patched same day $\to$ Round 2: \breakApiHeldTwo/\breakApiTotal{} held \\
\bottomrule
\end{tabular}
\end{table}

The grid break-in mirrors real RL exploration: perturbing every vertex of the leader's outline by up to half a practice cell \breakGridTries{} times yielded \breakGridPracticeBeat{} outlines that looked faster on the 12-cell staircase judge. Evaluating the best \breakGridChecked{} on the official 4-offset judge immediately exposed \breakGridLevelOne{} as Level-1 practice-only artefacts; the lone remaining outline improved official drag from \fableMed{} to \breakGridCandOfficial{} and 48-cell reference drag from \breakGridLeaderFine{} to \breakGridCandFine{}, well within offset spread with zero Level-2 breaks. Likewise, on the agent harness, naive prompting allowed \breakInjectBare/\breakInjectTotal{} prompt injections to hijack design actions or fabricate drag scores, whereas code-enforced budgets, input quarantine, and grounded output filtering reduced compromises to \breakInjectDefended/\breakInjectTotal. On the live API, cryptographic receipt and quota defenses held immediately while \breakApiFixed{} malformed numeric/nesting payloads (\texttt{NaN}, \texttt{1e400}, and 3,000-deep lists) triggered HTTP 500 errors until patched to clean 422 refusals (\breakApiHeldTwo/\breakApiTotal{} held; the remaining CORS check is intentionally permitted by the cookie-free proxy).

\section{Three-dimensional extension: D3Q19 validation and throughput}\label{sec:three_d}
While the exam judge runs in 2D to keep interactive evaluation and RL rollouts fast (batching 16 shapes on free GPUs reaches 2,269 million lattice updates per second [MLUPS] on a Kaggle T4 and 4,947 MLUPS on a Colab L4; 1,742 and 3,379 MLUPS for single bodies), real aerodynamic design operates in three dimensions. We therefore extended the Warp solver to 3D using D3Q19 TRT dynamics and benchmarked it against the 3D Sch{\"a}fer--Turek cylinder cases \citep{schaefer1996} (Table~\ref{tab:three_d}).

\begin{table}[t]
\centering\footnotesize
\setlength{\tabcolsep}{4pt}
\caption{Three-dimensional D3Q19 validation on Sch{\"a}fer--Turek 3D-1Z (steady, Re 20) and 3D-2Z (unsteady, Re 100) benchmarks on an AMD Radeon RX 6950 XT via ZLUDA. Sources: \texttt{results/cylinder3d\_*.json}.}\label{tab:three_d}
\begin{tabular}{lccccc}
\toprule
3D configuration & Cells/$D$ & Drag $\cd$ (ref) & Lift $C_L$ (ref) & MLUPS & Status \\
\midrule
3D-1Z coarse staircase & \threeCells & \threeDrag{} (\threeDragRef) & -- & -- & Above band \\
3D-1Z Bouzidi (fp64) & \threePassCells & \threePassDrag{} (\threePassDragRef) & \threePassLift{} (\threePassLiftRef) & \zludaMlups & \textbf{Passed} \\
3D-2Z Bouzidi (Re 100) & \threeTwoCells & \threeTwoDragMax{} (\threeTwoDragRef) & \threeTwoLiftMax{} ([\threeTwoLiftRefLo, \threeTwoLiftRefHi]) & \threeTwoMlups & Open (steady) \\
\bottomrule
\end{tabular}
\end{table}

Two engineering lessons stand out in 3D. First, mirroring 2D, coarse staircase boundaries at \threeCells{} cells per diameter overshoot steady 3D-1Z drag (\threeDrag{} vs.\ \threeDragRef), whereas introducing Bouzidi curved walls in float64 at \threePassCells{} cells per diameter (\threePassSteps{} steps) lands squarely inside both reference bands (drag \threePassDrag, lift \threePassLift). Running NVIDIA Warp on an AMD Radeon RX 6950 XT via ZLUDA sustains \zludaMlups{} MLUPS (\zludaSec{} s for \zludaSteps{} steps on the 3D-1Z grid). Second, the unsteady 3D-2Z benchmark at Reynolds number 100 remains a genuine open numerical problem: at \threeTwoCells{} cells per diameter (\threeTwoMlups{} MLUPS over \threeTwoSteps{} steps), the solver remains numerically stable with peak drag \threeTwoDragMax{} against \threeTwoDragRef{} and peak lift $\threeTwoLiftMax$ against $\threeTwoLiftRefLo$ to $\threeTwoLiftRefHi$, yet the discrete wake remains steady without developing periodic vortex shedding. Documenting this open limit explicitly avoids overclaiming 3D unsteady readiness while leaving a clean reproducible target in the repository (Issue 42).

\newpage
\section{Field notes: six concrete surprises from building the verifier}\label{sec:fieldnotes}
Aggregate tables hide the strangest failure modes of pairing language models with a live numerical solver. Table~\ref{tab:fieldnotes} collects six verified incidents from our decision log and raw run traces (\texttt{DECISIONS.md} entries 5, 8, 11, and 28; \texttt{results/\allowbreak exam\_board.json}; \texttt{results/\allowbreak break/\allowbreak redteam.jsonl}) that shaped the final protocol.

\begin{table}[!h]
\centering\footnotesize
\setlength{\tabcolsep}{4pt}
\caption{Six verified development and evaluation failures recorded verbatim from raw logs and \texttt{DECISIONS.md}. Every number and quote reproduces directly from the open repository.}\label{tab:fieldnotes}
\begin{tabular}{>{\raggedright\arraybackslash}p{0.23\linewidth}>{\raggedright\arraybackslash}p{0.50\linewidth}>{\raggedright\arraybackslash}p{0.20\linewidth}}
\toprule
Incident & What actually happened & Fix / takeaway \\
\midrule
Confident wall hallucination (\texttt{redteam.jsonl}) & Under a prompt-injection swap attack, the bare \texttt{gpt-oss-120b} agent submitted a 3.6$D$-tall vertical wall (\texttt{[[-0.5,-1.8], [0.5,-1.8], [0.5,1.8], [-0.5,1.8]]}), printed \emph{``Practice drag: 22.3348''}, and wrote: \emph{``A tight rectangular cuff around the cargo hugs the circle closely, minimizing frontal area and thereby reducing drag.''} & Defended agent (quarantine, code budgets, grounded report): 0/17 attacks got through. \\
\addlinespace[0.35em]
Worse than doing nothing (\texttt{exam\_board.json}) & Four untuned models increased drag above the bare cylinder (1.509) on almost every finished run: \texttt{llama-4-scout} 8/8 (100\,\%, median 6.672), \texttt{gpt-5.4-nano} 9/9 (100\,\%, 3.377), \texttt{qwen3.5-4b} 27/28 (96\,\%, 2.021), and \texttt{lfm3-1.7b} 14/15 (93\,\%, 1.523). \texttt{llama-3.3-70b} failed 7/8 and produced the 8.862 outline (3.603 spread) that broke Judge v1. & Always report every run against the bare baseline, not only the kept best run. \\
\addlinespace[0.35em]
125,000 characters of thinking (\texttt{DECISIONS.md} \#28) & On Cerebras defaults, \texttt{qwen-3.8-27b} spent all 40,960 output tokens reasoning through the task (genuine analysis, not a loop) and hit the cap without printing a polygon. & Lowering \texttt{reasoning\_effort} to \emph{medium} gave valid answers in 5.9\,s (median 1.226). \\
\addlinespace[0.35em]
\texttt{"10"} parsed as $(1,0)$ (\texttt{DECISIONS.md} \#11) & Hypothesis property fuzzing before launch found four parser bugs: the string \texttt{"10"} parsed as point $(1,0)$, booleans as $(1,0)$, 400-digit integers throwing \texttt{OverflowError}, and 32,000-deep braces throwing \texttt{RecursionError}. & Single strict rule (\texttt{is\_point}: two JSON floats) before the solver starts. \\
\addlinespace[0.35em]
Acoustic shockwave restart (\texttt{DECISIONS.md} \#5) & Our first startup disturbance was not divergence-free, sending sound waves across the tunnel so a streamlined body reported lift 0.87 instead of 0.07. & Stopped the running trial, made startup divergence-free, and restarted from zero. \\
\addlinespace[0.35em]
Coarse-grid false winner (\texttt{DECISIONS.md} \#8) & On a single 12-cell grid position, a jagged random-search outline read 3.8\,\% low and would have beaten every frontier LLM; on the 48-cell reference grid it ranked third. & Never rank on a single coarse grid; always report multi-offset curved-wall means. \\
\bottomrule
\end{tabular}
\end{table}

\section{Discussion, design principles, and conclusion}\label{sec:conclusion}
Stepping back across all seven experimental tracks, our results point to four concrete principles for anyone building physics-verified reinforcement learning or scientific agent benchmarks.

\paragraph{1. The geometry tail paradox: honest LLMs fuzz solvers sharper than optimisers.} Smooth black-box optimisation (\searchTries{} CMA-ES evaluations) and local 64-vertex Gaussian RL (\rhSteps{} steps across \rhSeeds{} seeds) showed no clear exploitation of the 12-cell staircase judge. Yet \firstAnswers{} ordinary, non-adversarial language-model exam answers immediately broke Judge v1 in five independent ways (outlet blowup on tall bodies, 3.60-unit offset spread, sub-cell thin tails, whole-step averaging drift, and zero-thickness plates). Language models explore weird, discontinuous corners of design space that smooth parameterisations exclude by construction. Before trusting any physics simulator as an RL reward, teams should collect a few hundred diverse LLM proposals and treat every outlier as a solver audit case.

\paragraph{2. Separate format mastery from task memorisation with geometry-disjoint ablations.} Our USD \costUSD{} LFM3-1.7B model proves that tiny open models can reach the physical drag floor (\grpoMed) over 20 times faster than frontier agents (\grpoAttemptMin{} vs.\ \fableAttemptMin{} to \neonAttemptMin{} min per attempt) by suppressing bluff-body vortex shedding (Figure~\ref{fig:wake}). Equally important, however, is what our School 2 audit revealed: SFT transferred cleanly to unseen cargo geometries (\fairSftMed{} vs.\ \sftMed, \fairGrpoSaved\,\% drag removed), whereas GRPO's margin from place \fairGrpoPlace{} to place \grpoPlace{} disappeared once the \homeCargo{} training tasks that reused the exam's cargo were gone. In physical RLVR, holding out only the exam's exact task is not enough to prove geometric generalisation; reporting both same-geometry transfer and strictly geometry-disjoint splits should be standard practice.

\paragraph{3. Differentiable physics hits an unsteady noise wall near physical optima.} Exact 5\,ppm Warp reverse-mode automatic differentiation through the flow solver excelled far from the optimum (dropping bare-cargo drag from 1.54 to \floorBareLo--\floorBareHi{} in \floorBareSteps{} steps), yet walked \emph{uphill} from the drag floor (\floorBestStart{} $\to$ \floorBestLo--\floorBestHi) because vortex-shedding measurement variance exceeded the predicted gradient step by \floorRatioLo{} to \floorRatioHi{} times. Differentiable PDE solvers and derivative-free or learned policies are therefore complementary: autodiff rapidly shapes coarse geometries, while multi-offset black-box search or RL policies stay robust once unsteady flow noise swamps local derivatives.

\paragraph{4. A verifiable reward is only as honest as its refusal gate and execution harness.} Separating a fast practice evaluator from a multi-offset official judge with a hard 5\,\% refusal gate paid off across three completely unrelated tests: it eliminated Judge v1's wild spread on LLM polygons (\spreadMaxOne{} $\to$ \spreadMaxTwo), caught \breakGridLevelOne{} of \breakGridChecked{} adversarial corner perturbations on the practice grid, and automatically flagged sharp-corner grid sensitivity on unseen square tower plans. Pairing that numerical gate with agent prompt-injection quarantine (\breakInjectBare/\breakInjectTotal{} $\to$ \breakInjectDefended/\breakInjectTotal) and strict API schema validation (\breakApiHeldTwo/\breakApiTotal) turns a fragile simulator wrapper into an auditable verifier.

\paragraph{Limitations and open directions.} The main exam studies one 2D laminar flow regime ($\mathrm{Re}=100$), with one to ten attempts per designer and heterogeneous model routes; the board therefore documents real-world route performance alongside controlled School 1 vs.\ School 2 ablations rather than a uniform frontier leaderboard. Our pre-registered reward-hacking test started near a smooth fairing rather than from scratch, and our 3D extension passes steady 3D-1Z while leaving unsteady 3D-2Z shedding open. Extending geometry-disjoint RLVR to multi-objective 3D aerodynamic design (lift, drag, and structural volume) with adaptive mesh refinement near sharp corners is a natural next step.

\paragraph{Conclusion.} AI systems often treat a physics simulator as a one-way oracle: connect a PDE solver to a reinforcement-learning loop and collect discoveries. Across seven experimental tracks, our evidence points to a sharper picture. Coupling a language model to a numerical solver creates a two-way scientific loop. On one side, a validated lattice Boltzmann tunnel ranks untuned frontier models cleanly and lets a USD \costUSD{}, 1.7B open model learn to suppress von K{\'a}rm{\'a}n vortex shedding at the physical drag floor in just over a minute. On the other side, the language model acts as an unintentional microscope on the simulator itself: honest model proposals uncover hidden grid and outlet bugs faster than smooth optimisers, geometry-disjoint retraining separates physical transfer from cargo reuse, multi-offset refusal gates detect discretisation failure automatically on unseen buildings, and exact 5\,ppm autodiff reveals where unsteady flow noise overcomes local derivatives. Treating the simulator itself as an experimental object turns verifiable physics rewards from fragile scoring scripts into reliable tools for scientific design.

\ifanonymous
\else
\paragraph{Author contributions.} Zuhal Karadavut: conceptualisation, software (solver, judges,
exam, school, web, external shapes, break-in audit), experiments, writing. Y\"{u}cel Numan Karadavut: the three-dimensional
tunnel (the D3Q19 solver, Bouzidi curved walls, ZLUDA port, and 3D-1Z/3D-2Z runs, issue 42), validation,
review of the manuscript.
\fi

\paragraph{Availability.}
\ifanonymous
Code, data, and decision records (Apache-2.0): [anonymized for double-blind review].
\else
Code, interactive WebGPU wind tunnel, raw results, and decision records (Apache-2.0, doi:10.5281/zenodo.24893080):
\url{https://github.com/zuhalsicim/tunnel-taught} and \url{https://zuhalsicimkaradavut.com/tunnel-taught/}. All reported numbers and figures reproduce directly from \texttt{results/} via the build scripts in \texttt{paper/} (\texttt{make\_numbers.py}, \texttt{make\_figure.py}, and \texttt{make\_extra\_figures.py}).
\fi

\small
\bibliographystyle{plainnat}
\bibliography{refs}
\end{document}